\documentclass[10pt,twocolumn,letterpaper]{article}

\usepackage[pagenumbers]{cvpr}

\usepackage{microtype}

\usepackage[table]{xcolor}
\usepackage{array}
\usepackage[breakable]{tcolorbox}

\definecolor{linkblue}{rgb}{0.21,0.49,0.74}
\usepackage[pagebackref,breaklinks,colorlinks,allcolors=linkblue]{hyperref}

\title{EvaMM: Relational Evidence Access in Multimodal Memory for Long-Video Reasoning}

\author{%
  Mingyue Yu\textsuperscript{1}\quad
  Xie Tianyidan\textsuperscript{1}\quad
  Yanlun Peng\textsuperscript{2}\quad
  Xin Huang\\[2pt]
  Jun Zhou\textsuperscript{3}\quad
  Peiyu Wang\textsuperscript{4}\quad
  Ying Tai\textsuperscript{1}\quad
  Zili Yi\textsuperscript{1}\\[5pt]
  \normalsize
  \textsuperscript{1}\,Nanjing University\quad
  \textsuperscript{2}\,Great Wall Motor\quad
  \textsuperscript{3}\,Dalian Maritime University\quad
  \textsuperscript{4}\,Facephys
}

\begin{document}
\maketitle 

\begin{abstract}
Long-video reasoning requires locating specific details in extensive video content, where important moments can be buried among similar recurring activities. Distinguishing and interpreting these details often depends on related context, while complex questions may require bringing together related evidence from different parts of the video. We introduce EvaMM, a multimodal memory framework for relational evidence access during memory construction and retrieval. During construction, EvaMM groups mutually supporting observations around a shared focus into an Evidence Note, and dynamically organizes related Notes into an Event spanning a coherent activity. During retrieval, a match on either a Note or an Event summary returns the corresponding Event together with all of its Notes, providing related evidence from the surrounding activity. To retrieve evidence across events, EvaMM can use relations expressed or implied by the question to link multiple Event searches or anchor a search to previously retrieved instances. EvaMM outperforms the strongest baselines across three long-video question-answering benchmarks, achieving 78.6\%, 78.0\%, and 80.0\% accuracy on EgoLifeQA, Ego-R1 Bench, and Video-MME (Long), respectively, with gains of 8.0, 4.7, and 2.3 percentage points. EvaMM also improves inference efficiency over the compared long-video memory systems, with fewer retrieval rounds and lower input token consumption per question.
Our code is available at \url{https://github.com/Yumy19/EvaMM}.
\end{abstract}

\section{Introduction}
\label{sec:intro}

\begin{figure}[!tb]
  \centering
  \includegraphics[width=\columnwidth]{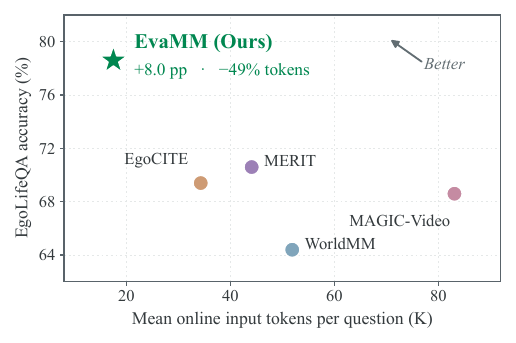}
  \caption{\textbf{Accuracy and online input cost on EgoLifeQA.}
  All methods use Qwen3.8-27B as their reasoning backbone. EvaMM scores 78.6\%, 8.0 percentage points above MERIT, while using 17.5K mean input tokens per question, 49\% fewer than EgoCITE.}
  \label{fig:evamm_efficiency}
\end{figure}

Long videos spanning hours or days capture a wide range of activities and interactions \cite{egolife,egor1}. Answering questions about such recordings requires locating specific details among extensive observations \cite{videomme,mlvu,longvideobench}. These details can be easily overlooked or confused with similar ones without the related context needed to distinguish and interpret them. Moreover, complex questions often require gathering evidence from different parts of the video~\cite{herbench}, and relationships expressed or implied by the question can help identify which pieces to consider together. These challenges call for organizing related details together and using relationships in the question to retrieve relevant evidence.

\begin{figure*}[t]
  \centering
  \includegraphics[width=\textwidth]{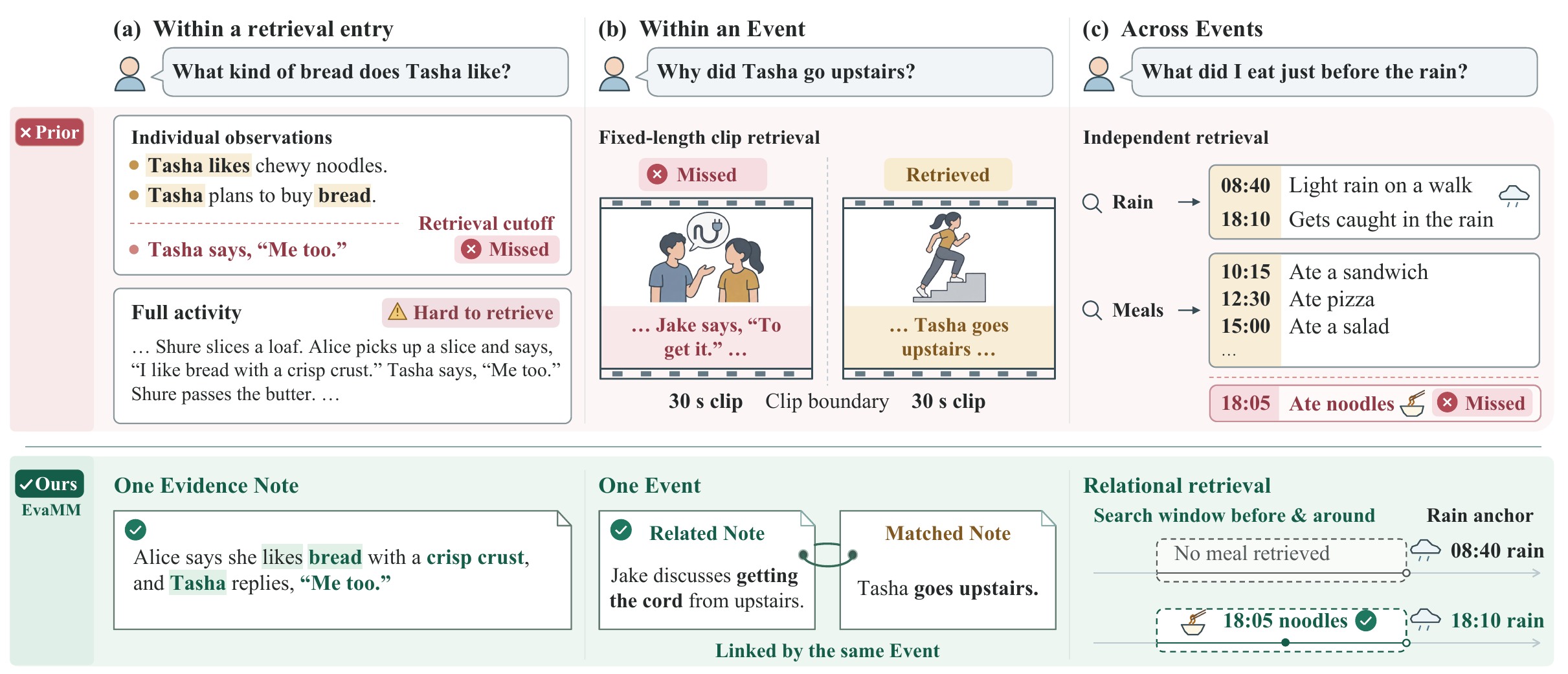}
  \caption{\textbf{Accessing relational evidence in long videos.}
  (a) Tasha's reply, when indexed on its own, lacks the preference it refers to and is missed by the search. A record of the full activity retains the exchange but dilutes it among unrelated details, making it harder to retrieve. EvaMM groups the preference and reply into a focused Evidence Note, making the exchange accessible through a single retrieval entry.
  (b) When fixed-length clips are used as retrieval units, Jake's discussion of getting the cord and Tasha's trip upstairs fall into separate clips, so a search that finds the trip can miss the earlier discussion. EvaMM associates both Notes with an Event spanning the clip boundary, so a match to the trip also returns the related discussion.
  (c) Independent meal retrieval misses a meal of noodles among similar meals. Restricting the search to before and around the candidate rain Events retrieves that meal together with the evening rain Event.}
  \label{fig:evamm_teaser}
\end{figure*}

Prior work has explored multi-scale representations \cite{videotree,worldmm,mmmem}, structured memories \cite{videoarm,m3agent,magicvideo,em2mem}, and fine-grained indexing \cite{merit,egocite} to organize and retrieve video information. Yet accessing a detail together with its related context remains challenging: the detail may be diluted in a broad representation, while fine-grained indexing may place related observations in separate entries (Fig.~\ref{fig:evamm_teaser}(a)). Many representations are also built from fixed-length video segments \cite{worldmm,magicvideo,merit}, which can divide evidence from the same activity across segments. As shown in Fig.~\ref{fig:evamm_teaser}(b), retrieving the clip of Tasha going upstairs may leave out Jake's earlier discussion about getting the cord. Expanding a retrieved segment's temporal neighborhood can recover additional context \cite{merit}, but also brings in unrelated content and may still miss parts of the activity beyond the expanded span.

For evidence distributed across a video, existing methods progressively gather information and infer relationships through multiple rounds of retrieval and reasoning \cite{worldmm,magicvideo,merit,egocite}. Some also use memory graphs or temporal cues to retrieve and select evidence \cite{magicvideo,egocite}. Although these approaches can surface related information, identifying evidence relative to a specific occurrence may still require additional reasoning over retrieved evidence or further searches to uncover evidence that better satisfies the relationship but may be obscured by similar activities. In Figure~\ref{fig:evamm_teaser}(c), for example, an independent meal search may miss the target meal among similar meals without constraining the search by its relation to the rain. Using relationships in the question to link searches or anchor them to retrieved instances can connect related evidence more directly and constrain the search scope to surface relevant evidence that might otherwise be missed, potentially reducing the need for additional retrieval and reasoning.

We introduce \textbf{EvaMM}, a multimodal memory framework for relational evidence access during memory construction and retrieval. During construction, EvaMM processes the incoming video in successive time windows and jointly constructs Evidence Notes and Events. Each Note groups mutually supporting observations that jointly describe a shared focus into a single retrieval entry. An Event organizes the Notes associated with a specific instance of an activity or interaction and has flexible boundaries that can extend across input windows. During retrieval, a query can match a Note or an Event summary to retrieve the corresponding Event together with all of its Notes, making related evidence from the same occurrence available together. To find evidence across activities, the retrieval agent can use relationships expressed or implied by the question to link queries within a search or anchor a search to previously retrieved instances. Across rounds, an Evidence Ledger organizes the retrieved evidence and preserves the relational paths produced by linked searches, giving the agent a clear view of the evidence and its relationships (Fig.~\ref{fig:evamm_overview}).

We evaluate EvaMM on EgoLifeQA \cite{egolife}, Ego-R1 Bench \cite{egor1}, and Video-MME (Long) \cite{videomme}, covering multi-day egocentric recordings and hour-scale general videos. EvaMM achieves 78.6\%, 78.0\%, and 80.0\% accuracy, respectively, exceeding the strongest baselines by 8.0, 4.7, and 2.3 percentage points, while using substantially fewer online input tokens than the compared memory systems (Fig.~\ref{fig:evamm_efficiency}). Ablation studies further demonstrate the contributions of evidence organization and relational retrieval.

In summary, we make three main contributions.

\begin{itemize}
    \item \textbf{Relational evidence organization.}
    We introduce a two-level memory representation that groups mutually supporting observations into focused Evidence Notes and organizes related Notes under Event instances. Each Note preserves context that helps distinguish and interpret its details, while its Event connects it to related evidence from the same activity.

    \item \textbf{Relational evidence retrieval.}
    EvaMM uses relationships expressed or implied by the question to link queries or anchor searches to retrieved instances, constraining the search to surface related evidence. An Evidence Ledger organizes the retrieved evidence and explicitly presents the paths returned by linked searches, preserving the relationships between matched instances.

    \item \textbf{Effective and efficient long-video reasoning.}
    EvaMM achieves consistent accuracy gains over prior baselines across multi-day egocentric recordings and hour-scale general videos, while requiring fewer retrieval rounds and online input tokens than the compared memory systems.
\end{itemize}

\section{Related Work}
\label{sec:rel}

\paragraph{Long-Video Understanding.}
Extending video-language models from short clips to long recordings has become a central goal in video understanding~\cite{videomme,mlvu,longvideobench}. As video duration increases, densely sampled frames become costly to process and can exceed a model's context limit. To handle longer sequences, prior work has explored duration-adaptive video encoding~\cite{timechat}, visual token compression~\cite{videoxl}, and streaming memory~\cite{flashvstream}. For video question answering, other methods construct a more compact input by summarizing clip captions~\cite{llovi} or selecting keyframes based on the question~\cite{videotree}. While these strategies broaden temporal coverage, compression and selective sampling may discard fine-grained information. To make additional details available at question time, Video-RAG~\cite{videorag} retrieves relevant text from the video to supplement the visual input.

\paragraph{Fine-Grained Evidence and Event Memory.}
Video memory systems build a searchable record of a video so that observations can be revisited when a question arises. Existing systems organize these observations at multiple scales~\cite{egolife,worldmm,videoarm,videolucy,hippomm} or around entities~\cite{m3agent} and events~\cite{em2mem}. EgoCITE~\cite{egocite} constructs context-augmented atomic indices, but related observations within a local interaction may still be indexed separately. MERIT~\cite{merit} indexes clips with multiple keys and expands their temporal neighborhoods at retrieval. This expansion can recover nearby context, but a fixed span may include substantial unrelated content while still excluding parts of an activity beyond that span. Our work groups mutually supporting observations around a shared focus into Evidence Notes and organizes these Notes into Events with flexible boundaries. Each Note is individually searchable, and a match on a Note or an Event summary returns all Notes from the corresponding Event even when the Event spans multiple input windows.

\paragraph{Evidence Retrieval and Reasoning.}
When evidence spans several occurrences, some methods use graph representations to organize and retrieve related information~\cite{lightrag,hipporag,videomindpalace}. MAGIC-Video~\cite{magicvideo} combines a multimodal memory graph with narrative chains to integrate information across time. Agentic methods gather evidence through successive searches~\cite{videoagent,egor1,egagent,worldmm}, and EgoCITE~\cite{egocite} uses temporal relevance scores conditioned on the question to guide evidence selection. When similar activities recur, these strategies may yield several plausible matches, and further reasoning or searches may be needed to identify evidence that satisfies the relationship expressed or implied by the question. Our work uses such relationships explicitly to link queries within a single search or to constrain a later search using one or more retrieved instances as anchors.
  
\section{Method}
\label{sec:method}

\begin{figure*}[t]
    \centering
    \includegraphics[width=\textwidth]{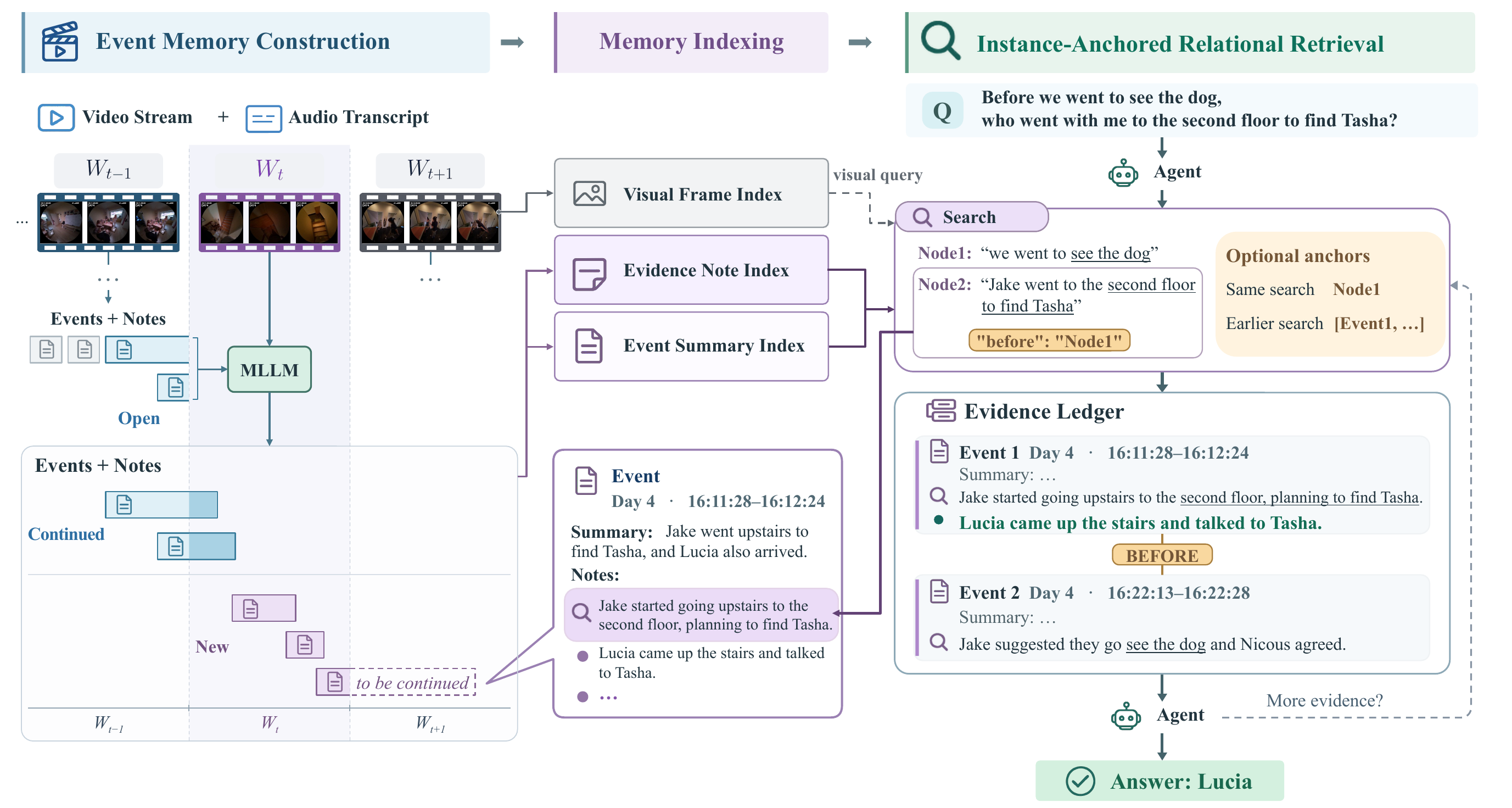}
    \caption{\textbf{Overview of EvaMM.} \textbf{Left: Event Memory Construction.} EvaMM processes multimodal observations in sequential windows, grouping mutually supporting observations into Evidence Notes and organizing related Notes into Events. Open Events can continue across windows. \textbf{Middle: Memory Indexing.} EvaMM indexes Event summaries, Evidence Notes, and video frames separately. \textbf{Right: Instance-Anchored Relational Retrieval.} Given a question, an agent links queries or anchors a search to previously retrieved instances using relationships in the question. In the example, the search for Jake's trip upstairs is constrained to precede each candidate visit to the dog. A match on a Note or an Event summary returns the corresponding Event with all its Notes. An Evidence Ledger organizes the retrieved evidence and preserves the relational paths from linked searches across rounds.}
    \label{fig:evamm_overview}
\end{figure*}

\subsection{Overview}
\label{sec:overview}

Figure~\ref{fig:evamm_overview} illustrates how EvaMM constructs memory from multimodal observations of long videos and retrieves related evidence to answer questions. Given a video, EvaMM processes it in sequential windows, grouping mutually supporting observations into Evidence Notes and organizing related Notes into Events. Open Events can continue across windows when supported by new observations (Sec.~\ref{sec:memory_construction}). Given a question, a retrieval agent searches Event summaries and Notes and can use relationships in the question to link queries or anchor searches to retrieved instances. A match on either index returns the corresponding Event together with all its Notes. Video frames are also indexed for on-demand visual retrieval. An Evidence Ledger organizes the retrieved evidence and preserves relational paths across retrieval rounds (Sec.~\ref{sec:retrieval}).

\subsection{Event Memory Construction}
\label{sec:memory_construction}

\paragraph{Evidence Notes and Events.}
Let $\mathcal{N}$ and $\mathcal{E}$ denote the sets of Evidence Notes and Events constructed from a video. An Evidence Note $n_i \in \mathcal{N}$ groups mutually supporting observations that jointly describe a shared focus into a single textual retrieval entry. Keeping these related observations together provides context for distinguishing and interpreting the details they describe. For example, a Note in Fig.~\ref{fig:evamm_overview} records Jake's trip upstairs together with his purpose of finding Tasha.

An Event $e_j \in \mathcal{E}$ represents a specific occurrence of a coherent local activity or interaction, which may involve multiple related actions or exchanges. It organizes the Evidence Notes associated with that occurrence and can extend across input windows when the activity continues. An Event is represented as
\begin{equation}
\begin{aligned}
e_j &= (s_j, \mathcal{N}_j, \mathcal{P}_j, \tau_j),\\
\mathcal{N}_j &= \{n_i\}_{i\in\mathcal{I}_j},
\end{aligned}
\label{eq:event_unit}
\end{equation}
where $s_j$ is a concise summary, $\mathcal{N}_j \subseteq \mathcal{N}$ is the set of associated Notes, $\mathcal{P}_j$ denotes the participants in the Event, and $\tau_j$ is its temporal span. Each Note belongs to a single Event and remains individually searchable. A match on a Note or an Event summary returns the corresponding Event together with all its Notes, bringing related evidence from the same occurrence together. The Event also provides a concrete instance for subsequent relational searches.

\paragraph{Joint Event and Note Generation.}
EvaMM processes multimodal observations in sequential temporal windows. Each window contains sampled video frames and, when available, speech transcripts and additional textual descriptions. Events whose activities or interactions are still in progress at the end of a window may remain open and be passed to the next window. For window $W_t$, a multimodal LLM receives the current observations along with the set $\mathcal{E}_{t-1}^{\mathrm{open}} \subseteq \mathcal{E}$ of Events left open at the end of $W_{t-1}$. When available, a short span of preceding dialogue is provided to help resolve references across windows.

The model jointly constructs Events and Notes, identifying new Events and determining which previously open Events continue. It also marks newly created or continuing Events as open when their activities or interactions are still in progress at the window boundary. A continuation requires evidence of the same activity or interaction around the window boundary. For a continuing Event, existing Notes are retained, newly supported Notes are added, and the summary is updated when needed. New Notes are supported by observations from the current window and linked to their sources. An Event is finalized when it is no longer open or, at the end of a window, when its duration reaches the configured limit.

\paragraph{Memory Indexing.}
EvaMM encodes Event summaries and Evidence Notes into dense embeddings and indexes them separately, so an Event can be located through its summary or an associated Note. To provide access to visual details beyond the textual memory, EvaMM also builds a separate visual index from frames sampled throughout the video. The index stores frame representations and timestamps, enabling relevant frames to be retrieved when needed.

\subsection{Instance-Anchored Relational Retrieval}
\label{sec:retrieval}

Given a question $q$, EvaMM uses an iterative retrieval agent to gather relevant evidence from memory. For questions with a cutoff time, retrieval is restricted to evidence available by the question's cutoff.

\paragraph{Event and Note Retrieval.}
For an Event search query $q_s$, EvaMM ranks Events using matches to their summaries or associated Notes. Each route combines dense similarity and BM25~\cite{bm25} scores normalized over the retrieval scope. A matched Note is mapped to its Event, and candidates from both routes are merged by Event identity. For an Event $e_j$, let $S_{\mathrm{sum}}(e_j,q_s)$ denote the score of its summary and $S_{\mathrm{note}}(e_j,q_s)$ the highest score among its Notes within the retrieval scope, denoted by $\mathcal{N}_j^{\mathrm{scope}}$:
\begin{equation}
\begin{aligned}
S_{\mathrm{sum}}(e_j,q_s)
&= S_{\mathrm{rel}}(s_j,q_s),\\
S_{\mathrm{note}}(e_j,q_s)
&= \max_{n_i \in \mathcal{N}_j^{\mathrm{scope}}} S_{\mathrm{rel}}(n_i,q_s),\\
S_{\mathrm{event}}(e_j,q_s)
&= \max\!\left(
S_{\mathrm{sum}}(e_j,q_s),
S_{\mathrm{note}}(e_j,q_s)
\right).
\end{aligned}
\label{eq:event_relevance}
\end{equation}
Here, $S_{\mathrm{rel}}$ is the combined dense and lexical score within the corresponding route. For each selected Event, EvaMM returns its summary together with all associated Notes. A match through an individual Note thus brings in related evidence from the same occurrence. Details of Event scoring are provided in Sec.~\ref{sec:evamm-supp-retrieval}.

\paragraph{Relational Search and Evidence Paths.}
At each retrieval round, the agent issues a structured search request containing one or more query nodes. Searches can include constraints on time or participants to narrow the retrieval scope.

The agent can use relational cues in the question to link queries within a search or anchor a search to previously retrieved instances. Within a search, a dependent query is evaluated separately for each candidate from an earlier query, preserving multiple possible matches. Across searches, stable identifiers allow previously retrieved instances to serve as anchors. In both cases, temporal constraints such as \texttt{before}, \texttt{after}, and \texttt{around} restrict the search scope relative to each referenced instance.

A relational path records matched instances and the relations between them. If a later query finds no match, a partial path can retain the earlier evidence. The same relation may be satisfied by multiple paths. The executor selects paths using a rank-based score:
\begin{equation}
S_{\mathrm{path}}(P)=\sum_{v\in P}\frac{w_v}{\log_2(r_v+2)},
\label{eq:path_score}
\end{equation}
where $v$ is a bound query node, $r_v$ is the zero-indexed retrieval rank of its matched instance, and $w_v$ is the node weight. For a given node weight, higher-ranked matches contribute more to the path score. The returned paths present related evidence together with the relations between matches. A path satisfying the specified constraints identifies a candidate combination; the evidence content must still be examined to determine whether it answers the question. Further details of path ranking are provided in Sec.~\ref{sec:evamm-supp-retrieval}.

In Figure~\ref{fig:evamm_overview}, the agent links a search for the visit to the dog with a search for Jake's trip upstairs before each candidate visit. The latter matches a Note, and the resulting path links its Event to the dog visit. A second Note in the same Event records that Lucia came up the stairs and talked to Tasha, supporting the answer Lucia.

\paragraph{Visual Evidence Access.}
For questions requiring visual details beyond textual memory, the agent can set a query node's type to \texttt{visual} to retrieve video frames on demand. Visual queries use the same temporal relations and can also be restricted to an Event's time span with \texttt{during}. Retrieved frames can serve as anchors for subsequent searches.

\paragraph{Evidence Ledger.}
Across retrieval rounds, the Evidence Ledger maintains a cumulative view of retrieved Events, Evidence Notes, frames, and relational paths. It assigns stable identifiers to Events and frames, allowing previously retrieved instances to serve as anchors in later searches. The Ledger deduplicates instances and organizes evidence chronologically while preserving the dependencies established by linked searches. This keeps each candidate associated with its related evidence, supporting the comparison of alternative matches and the integration of evidence for answering.

\section{Experiments}
\label{sec:exp}

\subsection{Experimental Setup}
\label{sec:setup}

\paragraph{Benchmarks and Metrics.}
We evaluate EvaMM on three long-video question answering benchmarks covering multi-day egocentric recordings and hour-scale general videos. EgoLifeQA~\cite{egolife} and Ego-R1 Bench~\cite{egor1} assess reasoning over extended egocentric experiences, including event recall, habits, and relations. Following WorldMM~\cite{worldmm}, we use 500 EgoLifeQA questions from the perspective of a single participant (A1: Jake) throughout our experiments and refer to this subset as EgoLifeQA hereafter. Video-MME (Long)~\cite{videomme} covers diverse domains and tasks, with videos lasting 30 to 60 minutes. Following the respective evaluation protocols, we report multiple-choice accuracy (\%) by category and overall.

\paragraph{Baselines.}
We compare EvaMM with general multimodal LLMs, retrieval-based methods, and multimodal memory systems (Tables~\ref{tab:egolife_egor1} and~\ref{tab:videomme}). For controlled comparisons, baselines marked with $^\dagger$ are reproduced with the same Qwen3.8-27B backbone; the remaining results are taken from the corresponding papers or reported by WorldMM~\cite{worldmm}.

\paragraph{Implementation Details.}
We deploy Qwen3.8-27B-FP8~\cite{qwen38} as EvaMM's reasoning backbone using vLLM~\cite{kwon2023efficient} on two NVIDIA RTX 4090 GPUs, with low reasoning effort for memory construction and medium reasoning effort for question answering. EvaMM processes videos in nominal 90-second windows and uses Qwen3-VL-Embedding-2B~\cite{qwen3vlembedding} for retrieval. Additional implementation and benchmark details are provided in Secs.~\ref{sec:evamm-supp-construction} and~\ref{sec:evamm-supp-eval}.

\begin{table*}[t]
  \caption{Category-wise performance comparison of EvaMM and baselines on EgoLifeQA and Ego-R1 Bench.
  All results are reported in accuracy (\%). $^\dagger$ denotes baselines evaluated under the unified Qwen3.8-27B~\cite{qwen38} backbone, while remaining results are taken from the original papers or reported by WorldMM~\cite{worldmm}.}
  \label{tab:egolife_egor1}
  \centering
  \footnotesize
  \setlength{\tabcolsep}{3.0pt}
  \begin{tabular}{
      @{}l
      *{5}{c}>{\columncolor{gray!12}}c
      *{5}{c}>{\columncolor{gray!12}}c
      @{}}
    \toprule
    & \multicolumn{6}{c}{\textbf{EgoLifeQA}}
    & \multicolumn{6}{c}{\textbf{Ego-R1 Bench}} \\
    \cmidrule(lr){2-7}
    \cmidrule(lr){8-13}
    Model
    & Ent. & EvR. & Hab. & Rel. & Task & Avg.
    & Ent. & EvR. & Hab. & Rel. & Task & Avg. \\
    \midrule

    \multicolumn{13}{@{}l}{\textit{\textbf{General MLLMs}}} \\

    Qwen3-VL-8B \cite{qwen3vl}
    & 35.2 & 30.2 & 39.3 & 46.4 & 46.0 & 38.6
    & 31.8 & 41.5 & 38.5 & 42.1 & 44.7 & 35.7 \\

    Gemini 2.5 Pro \cite{gemini25}
    & 43.2 & 40.5 & 41.0 & 55.2 & 52.4 & 46.4
    & 43.9 & 56.1 & 53.9 & 47.4 & 47.4 & 46.7 \\

    GPT-5 \cite{gpt5}
    & 47.2 & 42.1 & 47.5 & 53.6 & 55.6 & 48.6
    & 41.8 & 58.5 & 53.9 & 52.6 & 50.0 & 46.3 \\

    Qwen3.8-27B~\cite{qwen38} (Direct)$^\dagger$
    & 38.4 & 43.7 & 45.9 & 40.0 & 30.2 & 40.0 
    & 46.6 & 41.5 & 23.1 & 31.6 & 34.2 & 42.3 \\

    \midrule
    \multicolumn{13}{@{}l}{\textit{\textbf{RAG-based Methods}}} \\

    LightRAG~\cite{lightrag} (GPT-5)
    & 40.8 & 48.4 & 67.2 & 50.4 & 44.4 & 48.8
    & 54.0 & 61.0 & 46.2 & 42.1 & 42.1 & 52.3 \\

    HippoRAG 2~\cite{hipporag2} (GPT-5)
    & 48.8 & 60.3 & 70.5 & 60.8 & 66.7 & 59.6
    & 54.5 & 65.9 & 69.2 & 52.6 & 50.0 & 56.0 \\

    Video-RAG~\cite{videorag} (GPT-5)
    & 49.6 & 56.3 & 67.2 & 55.2 & 54.0 & 55.4
    & 48.7 & 58.5 & 53.9 & 47.4 & 44.7 & 49.7 \\

    \midrule
    \multicolumn{13}{@{}l}{\textit{\textbf{Memory-based Video MLLMs}}} \\

    EgoRAG~\cite{egolife} (GPT-5)
    & 40.0 & 56.3 & 62.3 & 54.4 & 52.4 & 52.0
    & 46.6 & 56.1 & 46.2 & 47.4 & 55.3 & 49.0 \\

    Ego-R1~\cite{egor1} (3B)
    & 51.2 & 53.2 & 63.9 & 50.4 & 50.8 & 53.0
    & 50.8 & 63.4 & 38.5 & 36.8 & 57.9 & 52.0 \\

    HippoMM~\cite{hippomm} (GPT-5)
    & 45.6 & 53.2 & 70.5 & 55.2 & 58.7 & 54.6
    & 51.9 & 56.1 & 46.2 & 52.6 & 57.9 & 53.0 \\

    M3-Agent~\cite{m3agent} (7B)
    & 44.4 & 54.8 & 62.3 & 56.8 & 54.0 & 53.5
    & 52.4 & 58.5 & 38.5 & 42.1 & 52.6 & 52.0 \\

    EM$^{2}$Mem~\cite{em2mem} (GPT-5)
    & 60.8 & 61.1 & 63.9 & 72.8 & 74.6 & 66.0
    & 74.6 & 53.7 & 69.2 & 47.4 & 57.9 & 67.7 \\

    WorldMM~\cite{worldmm} (Qwen3.8-27B)$^\dagger$
    & 60.8 & 61.9 & 62.3 & 71.2 & 65.1 & 64.4
    & 72.5 & 58.5 & 76.9 & 47.4 & 68.4 & 68.7 \\

    MAGIC-Video~\cite{magicvideo} (Qwen3.8-27B)$^\dagger$
    & 64.0 & 69.8 & 67.2 & 74.4 & 65.8 & 68.6
    & 74.6 & 61.0 & \textbf{84.6} & \textbf{68.4} & 65.8 & 71.7 \\

    EgoCITE~\cite{egocite} (Qwen3.8-27B)$^\dagger$
    & 68.8 & 69.1 & 68.9 & 67.2 & 76.2 & 69.4
    & 78.8 & \textbf{70.7} & 69.2 & 42.1 & 65.8 & 73.3 \\

    MERIT~\cite{merit} (Qwen3.8-27B)$^\dagger$
    & 68.8 & 71.4 & 72.1 & 69.6 & 73.0 & 70.6
    & 78.8 & 68.3 & 61.5 & \textbf{68.4} & 55.3 & 73.0 \\

    \midrule
    \multicolumn{13}{@{}l}{\textit{\textbf{Ours}}} \\

    \textbf{EvaMM (Qwen3.8-27B)}
    & \textbf{76.8} & \textbf{80.2} & \textbf{75.4} & \textbf{79.2} & \textbf{81.0} & \textbf{78.6}
    & \textbf{81.5} & 68.3 & 76.9 & \textbf{68.4} & \textbf{76.3} & \textbf{78.0} \\

    \bottomrule
  \end{tabular}
\end{table*}

\begin{table*}[t]
  \caption{Category-wise performance breakdown of EvaMM and baselines on Video-MME (Long).
  All results are reported in accuracy (\%). $^\dagger$ denotes models evaluated under the unified Qwen3.8-27B~\cite{qwen38} backbone, while remaining results are taken from the original papers or reported by WorldMM~\cite{worldmm}.}
  \label{tab:videomme}
  \centering
  \footnotesize
  \setlength{\tabcolsep}{3.0pt}
  \begin{tabular}{@{}l*{12}{c}>{\columncolor{gray!12}}c@{}}
    \toprule
    Model & ARES & AREC & ATTR & CNT & ISYN & OCR
    & ORES & OREC & SPER & SRES & TPER & TRES & Avg. \\
    \midrule

    \multicolumn{14}{@{}l}{\textit{\textbf{General MLLMs}}} \\

    Qwen3-VL-8B \cite{qwen3vl}
    & 62.2 & 54.0 & 51.9 & 43.8 & 68.1 & 42.9
    & 62.9 & 57.4 & 33.3 & 45.5 & 33.3 & 67.0 & 61.0 \\

    Gemini 2.5 Pro \cite{gemini25}
    & 56.9 & 47.6 & 66.7 & 41.7 & 71.8 & 57.1
    & 53.3 & 40.7 & 0.0 & 72.7 & 66.7 & 48.4 & 55.7 \\

    GPT-5 \cite{gpt5}
    & 71.1 & 69.8 & 70.4 & 47.9 & 88.3 & 57.1
    & 75.8 & 74.1 & 33.3 & 72.7 & 50.0 & 75.8 & 74.3 \\

    Qwen3.8-27B~\cite{qwen38} (Direct)$^\dagger$
    & 65.6 & 50.8 & 66.7 & 58.3 & 82.2 & 64.3 & 71.3 & 61.1 & 0.0 & \textbf{90.9} & \textbf{83.3} & 75.8 & 69.7 \\

    \midrule
    \multicolumn{14}{@{}l}{\textit{\textbf{RAG-based Methods}}} \\

    LightRAG~\cite{lightrag} (GPT-5)
    & 41.7 & 30.2 & 40.7 & 35.4 & 54.0 & 50.0
    & 46.7 & 61.1 & 33.3 & 45.5 & 50.0 & 52.8 & 46.6 \\

    HippoRAG 2~\cite{hipporag2} (GPT-5)
    & 45.6 & 47.6 & 40.7 & 37.5 & 52.2 & 42.9
    & 52.9 & 64.8 & \textbf{66.7} & 54.5 & 50.0 & 70.3 & 52.1 \\

    Video-RAG~\cite{videorag} (GPT-5)
    & 51.7 & 47.6 & 37.0 & 39.6 & 49.7 & 57.1
    & 62.1 & 68.5 & \textbf{66.7} & 45.5 & 50.0 & 68.1 & 55.4 \\

    \midrule
    \multicolumn{14}{@{}l}{\textit{\textbf{Memory-based Video MLLMs}}} \\

    EgoRAG~\cite{egolife} (GPT-5)
    & 31.1 & 55.6 & 33.3 & 22.9 & 41.1 & 28.6
    & 44.6 & 48.2 & 33.3 & 54.5 & 66.7 & 48.4 & 41.1 \\

    Ego-R1~\cite{egor1} (3B)
    & 37.2 & 52.4 & 40.7 & 35.4 & 38.0 & 35.7
    & 42.1 & 51.9 & \textbf{66.7} & 63.6 & 50.0 & 52.8 & 42.7 \\

    HippoMM~\cite{hippomm} (GPT-5)
    & 41.1 & 42.9 & 55.6 & 35.4 & 38.7 & 35.7
    & 37.9 & 53.7 & 33.3 & 54.5 & 50.0 & 47.3 & 41.6 \\

    M3-Agent~\cite{m3agent} (7B)
    & 52.2 & 57.1 & 59.3 & 45.8 & 51.5 & 42.9
    & 54.6 & 64.8 & 33.3 & 45.5 & 50.0 & 71.4 & 55.3 \\

    WorldMM~\cite{worldmm} (GPT-5)
    & \textbf{81.1} & 73.0 & 70.4 & 54.2 & 85.3 & 42.9
    & 75.0 & \textbf{77.8} & 33.3 & 72.7 & 66.7 & 79.1 & 76.6 \\

    EM$^{2}$Mem~\cite{em2mem} (GPT-5)
    & 77.2 & \textbf{76.2} & 77.8 & \textbf{64.6}
    & 80.7 & 64.3 & 77.0 & \textbf{77.8} & 33.3
    & 81.8 & 50.0 & 79.1 & 76.8 \\

    MERIT~\cite{merit} (GPT-5)
    & 78.3 & 68.3 & 81.5 & 54.2
    & 87.7 & 64.3 & 79.2 & 74.1
    & 33.3 & \textbf{90.9} & \textbf{83.3} & 75.8
    & 77.7 \\

    MERIT~\cite{merit} (Qwen3.8-27B)$^\dagger$
    & 73.9 & 61.9 & \textbf{88.9} & 45.8 & 85.9 & 50.0 
    & 77.0 & 64.8 & 33.3 & \textbf{90.9} & 66.7 & 72.5
    & 74.0 \\

    \midrule
    \multicolumn{14}{@{}l}{\textit{\textbf{Ours}}} \\

    \textbf{EvaMM (Qwen3.8-27B)}
    & 77.8 & 68.3 & 85.2 & 60.4 & \textbf{89.6} & \textbf{71.4} & \textbf{81.7} & \textbf{77.8} & 33.3 & \textbf{90.9} & 66.7 & \textbf{83.5} & \textbf{80.0} \\

    \bottomrule
  \end{tabular}
\end{table*}

\subsection{Main Results}
\label{sec:main_results}

\paragraph{Multi-Day Egocentric Benchmarks.}
EvaMM achieves the highest overall accuracy on both egocentric benchmarks, reaching 78.6\% on EgoLifeQA and 78.0\% on Ego-R1 Bench (Table~\ref{tab:egolife_egor1}). With the same reasoning backbone, it outperforms the strongest baselines, MERIT~\cite{merit} on EgoLifeQA and EgoCITE~\cite{egocite} on Ego-R1 Bench, by 8.0 and 4.7 percentage points, respectively. On EgoLifeQA, all 500 questions draw on a single memory of a seven-day recording. EvaMM leads across all five categories, with its largest margins on Event Recall and Entity, reaching 80.2\% and 76.8\% accuracy and exceeding the strongest baselines by 8.8 and 8.0 percentage points, respectively. Questions in these categories can require distinguishing specific occurrences or object details among similar observations, consistent with EvaMM's fine-grained indexing and retrieval of related evidence from the same occurrence.

\paragraph{General Long Videos.}
The improvements extend to general long videos. On Video-MME (Long), EvaMM achieves 80.0\% accuracy, outperforming MERIT~\cite{merit} by 6.0 percentage points with the same backbone and by 2.3 points compared with the GPT-5-based version of MERIT (Table~\ref{tab:videomme}). On Temporal Reasoning, EvaMM reaches 83.5\%, exceeding the strongest baseline by 4.4 percentage points and same-backbone MERIT by 11.0 points. This result is consistent with EvaMM's use of temporal relations to constrain retrieval and connect evidence across occurrences.

\begin{table}[t]
\centering
\caption{Retrieval hit rate (\%) on EgoLifeQA and Ego-R1 Bench.}
\label{tab:hit_rate}
\resizebox{0.80\columnwidth}{!}{%
\begin{tabular}{lcc}
\toprule
\textbf{Method} & \textbf{EgoLifeQA} & \textbf{Ego-R1 Bench} \\
\midrule
WorldMM~\cite{worldmm} & 54.6 & 56.7 \\
MERIT~\cite{merit} & 34.4 & 46.7 \\
MAGIC-Video~\cite{magicvideo} & 57.0 & 46.7 \\
EgoCITE~\cite{egocite} & 55.0 & 65.3 \\
\midrule
\textbf{EvaMM} & \textbf{71.0} & \textbf{69.7} \\
\bottomrule
\end{tabular}%
}
\end{table}

\paragraph{Retrieval Performance.}
To examine whether the retrieved evidence covers the moment relevant to a question, we measure temporal hit rate following EgoCITE~\cite{egocite}. A question counts as a hit if at least one retrieved memory item overlaps the annotated target time. EvaMM achieves 71.0\% on EgoLifeQA and 69.7\% on Ego-R1 Bench (Table~\ref{tab:hit_rate}), exceeding MAGIC-Video~\cite{magicvideo} and EgoCITE~\cite{egocite}, the respective strongest baselines, by 14.0 and 4.4 percentage points. While a hit indicates temporal overlap with the annotated target, answering a question may also require identifying the relevant detail and connecting it to other evidence.

\subsection{Ablation Studies}
\label{sec:ablation}

We study the effects of the two levels of evidence organization and relational retrieval through ablations on EgoLifeQA. Alongside accuracy, we report retrieval rounds and input/output tokens averaged per question to assess the effects on inference efficiency.

\begin{table}[t]
\centering
\caption{
Ablation of Evidence Notes and Event-level retrieval on EgoLifeQA.
$\Delta$ denotes the accuracy change relative to EvaMM.
}
\label{tab:ablation_memory}
\resizebox{\columnwidth}{!}{%
\begin{tabular}{lccccc}
\toprule
\textbf{Variant}
& \textbf{Acc. (\%)}
& $\Delta$ \textbf{(pp)}
& \textbf{Rounds}
& \textbf{Input (k)}
& \textbf{Output (k)} \\
\midrule
Event Summary Index
& 73.8 & $-4.8$ & 1.5 & 16.6 & 1.7 \\
Atomic Keys~\cite{egocite}
& 74.2 & $-4.4$ & \textbf{1.4} & 24.6 & 1.8 \\
Matched Notes Only
& 71.6 & $-7.0$ & 1.9 & \textbf{5.8} & \textbf{1.1} \\
\midrule
\textbf{EvaMM}
& \textbf{78.6} & -- & \textbf{1.4} & 17.5 & 1.7 \\
\bottomrule
\end{tabular}%
}
\par\smallskip
\begin{minipage}{\columnwidth}
\footnotesize
Atomic Keys uses atomic entries from EgoCITE.
\end{minipage}
\end{table}

\begin{table}[t]
\centering
\caption{
Ablation of relational retrieval on EgoLifeQA.
$\Delta$ denotes the accuracy change relative to EvaMM.
}
\label{tab:ablation_retrieval}
\resizebox{\columnwidth}{!}{%
\begin{tabular}{lccccc}
\toprule
\textbf{Variant}
& \textbf{Acc. (\%)}
& $\Delta$ \textbf{(pp)}
& \textbf{Rounds}
& \textbf{Input (k)}
& \textbf{Output (k)} \\
\midrule
Independent Retrieval
& 75.8 & $-2.8$ & 1.6 & 21.7 & \textbf{1.3} \\
Relational Search
& 77.0 & $-1.6$ & 1.5 & 18.9 & 1.4 \\
\midrule
\textbf{EvaMM}
& \textbf{78.6} & -- & \textbf{1.4} & \textbf{17.5} & 1.7 \\
\bottomrule
\end{tabular}%
}
\par\smallskip
\begin{minipage}{\columnwidth}
\footnotesize
The first two variants do not use the Evidence Ledger. EvaMM uses relational search with the Evidence Ledger.
\end{minipage}
\end{table}

\paragraph{Effect of Evidence Notes.}
Using only Event summaries for retrieval reduces accuracy by 4.8 percentage points, highlighting the value of fine-grained indexing (Table~\ref{tab:ablation_memory}). Replacing Evidence Notes with atomic keys from EgoCITE~\cite{egocite} lowers accuracy by 4.4 points and increases input tokens from 17.5K to 24.6K per question, despite similar average numbers of retrieval rounds. Together, these results suggest that Evidence Notes provide a useful intermediate granularity between broad activity descriptions and individually indexed observations, preserving fine-grained details while grouping mutually supporting observations around a shared focus.

\paragraph{Effect of Event-Level Retrieval.}
We examine whether retrieving related evidence at the Event level improves answer accuracy beyond the matched Notes alone. Although returning only matched Notes reduces input tokens, it lowers accuracy by 7.0 percentage points and increases average retrieval rounds from 1.4 to 1.9. This tradeoff suggests that the additional Notes provide useful related evidence from the same occurrence, even when only one Note matches the query. Together with the preceding ablations, these results support fine-grained indexing paired with Event-level retrieval.

\paragraph{Effect of Relational Retrieval.}
We evaluate relational retrieval by progressively introducing relational search and the Evidence Ledger to an independent-search baseline (Table~\ref{tab:ablation_retrieval}). Relational search without the Ledger improves accuracy from 75.8\% to 77.0\% while reducing input tokens from 21.7K to 18.9K per question and average retrieval rounds from 1.6 to 1.5. By constraining the search scope and connecting related evidence, relational search may reduce the need to examine less relevant candidates or conduct follow-up searches, thereby limiting the input context processed by the agent. Incorporating the Ledger further raises accuracy to 78.6\% and reduces input tokens to 17.5K. By preserving relational paths and deduplicating retrieved evidence across rounds, the Ledger makes connections between candidate matches explicit while limiting redundancy in the accumulated context. This may help the agent compare and integrate related evidence with fewer input tokens. Overall, the full system improves accuracy while using fewer input tokens and retrieval rounds, consistent with more direct access to related evidence.

\subsection{Efficiency Analysis}
\label{sec:efficiency}

\begin{table}[t]
\centering
\caption{
Memory text size and inference efficiency on EgoLifeQA.
Retrieval rounds, input/output tokens, and latency are averaged
per question.
}
\label{tab:efficiency}
\resizebox{\columnwidth}{!}{%
\begin{tabular}{lccccc}
\toprule
\textbf{Method}
& \textbf{Mem. Text}
& \textbf{Rounds}
& \textbf{Input Tok.}
& \textbf{Output Tok.}
& \textbf{Latency (s)} \\
\midrule
WorldMM~\cite{worldmm}
& 2.25M & 1.90 & 51.9K & 8.6K & 476.8 \\
MERIT~\cite{merit}
& 1.10M & 1.63 & 44.1K & 4.7K & 304.9 \\
MAGIC-Video~\cite{magicvideo}
& 2.42M & 2.89 & 83.1K
& 2.8K & 381.5 \\
EgoCITE~\cite{egocite}
& 1.70M & 3.61 & 34.3K & 3.6K & 210.1 \\
\midrule
\textbf{EvaMM}
& \textbf{0.73M} & \textbf{1.41}
& \textbf{17.5K} & \textbf{1.7K} & \textbf{138.9} \\
\bottomrule
\end{tabular}%
}
\par\smallskip
\begin{minipage}{\columnwidth}
\footnotesize
Memory text size is measured in tokens using the Qwen3.8 tokenizer. Retrieval rounds count search calls only.
\end{minipage}
\end{table}

We compare EvaMM with other memory systems on EgoLifeQA in terms of memory size and per-question inference cost (Table~\ref{tab:efficiency}). Each system builds a memory of the same seven-day recording and reuses it across questions. EvaMM's Event summaries and Evidence Notes form a compact textual memory of 0.73M tokens, about one third smaller than the smallest baseline memory (1.10M tokens). Despite this compact representation, EvaMM achieves the highest answer accuracy among the compared systems (Table~\ref{tab:egolife_egor1}).

At inference time, EvaMM achieves the lowest input and output token usage, at 17.5K and 1.7K per question, respectively, representing reductions of 49.0\% and 39.3\% relative to the strongest baseline for each metric. It also averages 1.41 retrieval rounds per question, compared with 1.63 for MERIT, the baseline requiring the fewest rounds. Under the same local deployment, EvaMM averages 138.9 seconds per question, compared with 210.1 seconds for EgoCITE, the fastest baseline.

\section{Conclusion}
\label{sec:conclusion}

We presented EvaMM, a multimodal memory framework for relational
evidence access in long-video reasoning. EvaMM groups mutually
supporting observations into individually searchable Evidence Notes
and organizes related Notes into Events, bringing evidence from the
same occurrence together during retrieval. To find evidence across
occurrences, the retrieval agent can use relationships expressed or
implied by the question to link queries or anchor searches to previously
retrieved instances. An Evidence Ledger organizes the retrieved evidence
and preserves relational paths across rounds. EvaMM outperforms the
strongest baselines on EgoLifeQA, Ego-R1 Bench, and Video-MME (Long).
Ablation studies support the benefits of this evidence organization and
relational retrieval, while efficiency comparisons show fewer retrieval
rounds and lower total token consumption than the compared memory systems.

\paragraph{Limitations and Future Work.}
EvaMM relies on model-generated Evidence Notes to build a compact
textual memory. During construction, the model may occasionally omit
details from the original observations or generate inaccurate
evidence, which can affect subsequent retrieval and reasoning. Although
on-demand visual retrieval provides access to raw frames, the relevant
evidence may not always be recovered if it was omitted or
misrepresented during memory construction. Future work could improve
the faithfulness and coverage of the memory through stronger grounding
and verification against the original observations.

{
    \small
    \bibliographystyle{ieeenat_fullname}
    \bibliography{main}
}

\clearpage
\setcounter{page}{1}
\renewcommand{\thepage}{S\arabic{page}}
\appendix

\setcounter{figure}{0}
\renewcommand{\thefigure}{S\arabic{figure}}
\providecommand{\theHfigure}{}
\renewcommand{\theHfigure}{supp.\arabic{figure}}
\setcounter{table}{0}
\renewcommand{\thetable}{S\arabic{table}}
\providecommand{\theHtable}{}
\renewcommand{\theHtable}{supp.\arabic{table}}
\captionsetup{hypcap=false}

\maketitlesupplementary
\begin{figure*}[!t]
  \centering
  \includegraphics[width=.83\textwidth]{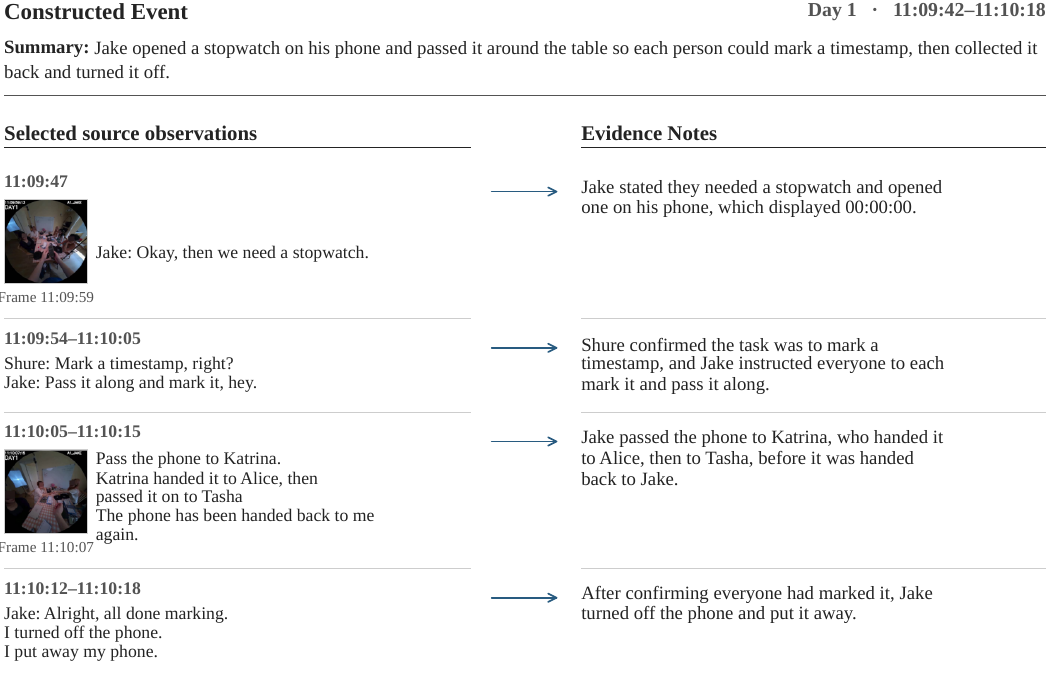}
  \caption{Evidence Notes and their supporting source observations from the
  same Event in Jake's EgoLife recording. Event and Note texts are condensed.}
  \label{fig:evamm-supp-notes}
\end{figure*}

\section{Implementation Details}
\subsection{Event Memory Construction}
\label{sec:evamm-supp-construction}

\paragraph{Input preparation and frame sampling.}
For EgoLifeQA~\cite{egolife}, we construct memory from the seven-day recording of Jake, the EgoLife participant designated A1. The inputs comprise sampled video frames, dataset captions, and speaker-attributed transcripts. We process the recording sequentially in nominal 90-second windows, adjusting window boundaries to keep utterances intact and merging short final segments with the preceding window. Up to 30 seconds of preceding dialogue is provided to help resolve references. Each new Evidence Note cites observations from the current window, as illustrated in Fig.~\ref{fig:evamm-supp-notes}. In this example, the Event groups observations from a single phone-passing occurrence. One Note records the stopwatch setup, while another records the order in which the phone is passed. These Notes describe different information focuses within the same occurrence.

For frame sampling, we decode candidate frames at 2\,fps and detect visual scenes using PySceneDetect. We then sample up to five evenly spaced frames from each scene. The model uses these frames and the available text to identify local activities and interactions and construct Events. We use the same nominal window size and scene-uniform frame-sampling strategy for Ego-R1 Bench and Video-MME (Long).

\paragraph{Cross-window Event continuation.}
The model marks Events that remain active at the end of a window as open. These Events are supplied with the next window, where the model decides whether each Event continues. Continuations are matched one-to-one using observations within five seconds of the shared boundary. For a continued Event, the builder retains existing Notes, adds newly supported Notes, and updates the summary when necessary. An open Event reaching 180 seconds is closed at the next window boundary. The resulting memory for Jake's seven-day recording contains 3,225 Events, with a median duration of 41 seconds and a median of five Notes per Event.

\paragraph{Atomic keys in the granularity ablation.}
For the atomic-key variant in Table~\ref{tab:ablation_memory}, we attach each EgoCITE~\cite{egocite} action or utterance to every Event whose original interval overlaps its supporting clip for a positive duration. We extend the Event bounds to cover the attached evidence and update its availability time. All assignments use the original Event intervals.

\subsection{Instance-Anchored Relational Retrieval}
\label{sec:evamm-supp-retrieval}

\paragraph{Temporal visibility at question time.}
For a timestamped question, the reference time determines the evidence cutoff. A finalized Event becomes eligible once its recorded availability time has been reached. For an Event still in progress at the cutoff, the retriever can form a temporary entry with a placeholder summary, using only Notes whose supporting observations end before the cutoff.

\paragraph{Hybrid scoring and candidate resolution.}
Each search call contains one to three query nodes targeting Events or still frames. For an Event query, EvaMM searches Event summaries and Evidence Notes through separate indices. Within each route, embedding similarity is computed using the query text. BM25~\cite{bm25} uses the provided keywords when available and otherwise uses the query text. The two scores are min--max normalized over the eligible entries and combined with weights of $0.7$ and $0.3$, respectively. A matched Note is mapped to its owning Event, and the scores are combined as in Eq.~\eqref{eq:event_relevance}. If no Notes fall within the retrieval scope, the maximum over Notes is set to $-\infty$. This gives the agent access to the Event and its associated Notes when either route identifies a relevant candidate. The agent's evidence view includes the Event summary and its associated Notes, so a matched detail can be examined alongside other evidence from the same occurrence. When the accumulated view exceeds its presentation budget, the Ledger can reduce older Events to summaries or omit them.

Frame search ranks visual candidates by embedding similarity. The Event, Note, and frame indices use Qwen3-VL-Embedding-2B. The default minimum similarity threshold is $0.3$ for each retrieval route.

\paragraph{Instance anchors and linked queries.}
An anchor refers to an Event or frame retrieved in an earlier call. Temporal filters such as \texttt{before}, \texttt{after}, and
\texttt{around} restrict a new search relative to that instance; a frame
anchor uses its capture time. Within a call, a later node can refer to an earlier node, and the executor applies the relation separately to each candidate of the earlier node. For example, a visual query with
\texttt{during=Node1} searches within each candidate Event's interval.
Each resulting path records a particular combination of instances that satisfies the specified relation. For example, in the tofu question in Fig.~\ref{fig:evamm-supp-anchor}, one node identifies a tofu-making Event and another identifies an Event after it. Different candidate bindings produce different paths, whose contents the agent can inspect when selecting an answer.

\paragraph{Relational path ranking.}
The executor returns up to 20 ranked paths per call. A bound node at zero-indexed rank $r$ contributes $w/\log_2(r+2)$ to the path score, which sums the contributions of its bound nodes. The weight is $w=1$ for an independent Event node and $w=1.25$ for a dependent node, including a dependent visual node. A partial path retains upstream evidence when a later query has no match.

\raggedbottom
\begin{figure*}[!t]

\centering
\includegraphics[width=.72\textwidth]{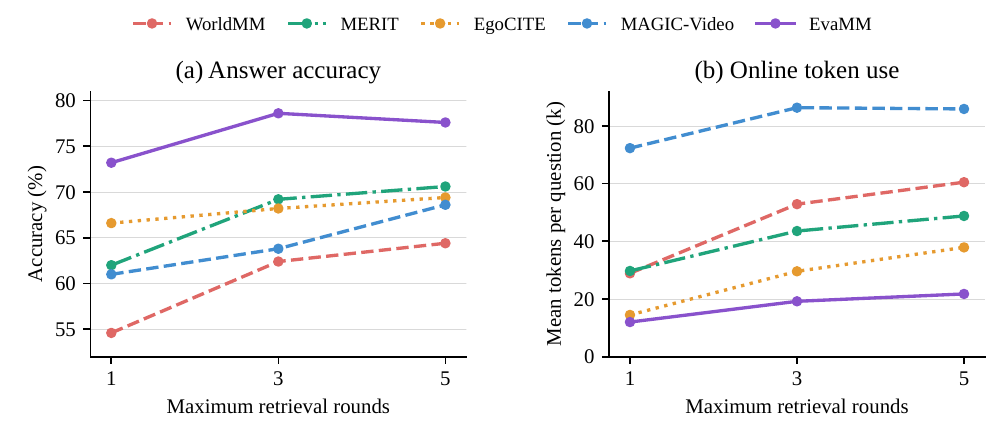}
\captionof{figure}{EgoLifeQA accuracy (left) and mean online token use per question
(right) under matched retrieval-round limits. Tokens include model inputs and outputs.}
\label{fig:evamm-supp-budget}
\medskip
\centering
\captionof{table}{EgoLifeQA results under matched retrieval-round limits.
The columns within each metric indicate the maximum number of retrieval rounds allowed. Token counts include both input and output tokens. Tokens and retrieval rounds are averaged per question.}
\label{tab:evamm-supp-budget}
\smallskip
\small
\begin{tabular}{@{}l rrr rrr rrr@{}}
\toprule
 & \multicolumn{3}{c}{Accuracy (\%)} & \multicolumn{3}{c}{Avg. Tok. (K)} & \multicolumn{3}{c}{Avg. Rounds} \\
\cmidrule(lr){2-4}\cmidrule(lr){5-7}\cmidrule(l){8-10}
Method / Max. Rounds & 1 & 3 & 5 & 1 & 3 & 5 & 1 & 3 & 5 \\
\midrule
WorldMM & 54.6 & 62.4 & 64.4 & 28.90 & 52.89 & 60.50 & 1.00 & 1.69 & 1.90 \\
MERIT & 62.0 & 69.2 & 70.6 & 29.73 & 43.57 & 48.80 & 1.00 & 1.49 & 1.63 \\
EgoCITE & 66.6 & 68.2 & 69.4 & 14.48 & 29.60 & 37.90 & 1.00 & 2.86 & 3.61 \\
MAGIC-Video & 61.0 & 63.8 & 68.6 & 72.31 & 86.34 & 85.90 & 1.00 & 1.73 & 2.89 \\
\textbf{EvaMM} & \textbf{73.2} & \textbf{78.6} & \textbf{77.6} & \textbf{12.01} & \textbf{19.20} & \textbf{21.76} & 1.00 & \textbf{1.41} & \textbf{1.57} \\
\bottomrule
\end{tabular}\par\medskip
\end{figure*}

\section{Evaluation and Additional Results}
\label{sec:evamm-supp-eval}

\subsection{Benchmark Protocols}

\textbf{EgoLifeQA}~\cite{egolife}.
We evaluate the 500 questions associated with Jake's seven-day EgoLife recording. They share one memory built from the recording. Each question is evaluated using its own reference-time cutoff. We use Qwen3.8-27B-FP8 with temperature~1 for both memory construction and question answering, with low and medium reasoning effort, respectively.

\smallskip\par\noindent\textbf{Ego-R1 Bench}~\cite{egor1}.
We evaluate 50 questions for each of the six wearers (300 total), with a separate memory per wearer. We use the same model settings as for EgoLifeQA.

\smallskip\par\noindent\textbf{Video-MME (Long)}~\cite{videomme}.
The evaluation covers 300 videos (three questions per video). The three questions for each video share one memory built from sampled frames and available video subtitles, supplemented by precomputed automatic speech recognition (ASR) transcripts where subtitles are missing. We use the same model settings as for EgoLifeQA.

\subsection{Memory Construction Cost}
\label{sec:evamm-supp-construction-cost}
We report the total input and output tokens used to construct EvaMM's memory for each benchmark. Jake's seven-day EgoLife recording spans approximately 52.2 hours and requires 34.68M tokens. The six recordings used for Ego-R1 Bench span approximately 266.7 hours in total and require 184.70M tokens. The 300 Video-MME (Long) videos span approximately 205.5 hours and require 127.75M tokens. These totals correspond to approximately 0.66M, 0.69M, and 0.62M tokens per hour, respectively. To simulate real-world video input, EvaMM processes video frames alongside textual inputs during memory construction, introducing additional visual processing compared with caption-based memory construction~\cite{egocite,merit}. Memory is constructed once and reused across questions; the per-question token consumption and latency in Table~\ref{tab:efficiency} measure retrieval and answering after construction.

\subsection{Evaluation Measures}
\paragraph{Retrieval rounds and token consumption.}
Following prior work~\cite{worldmm,merit}, we report the number of retrieval rounds per question. For EvaMM, a search call counts as one round, including when it contains multiple query nodes. The final answer is not counted as a retrieval round. In the budget comparison, token counts include both input and output tokens and are averaged over questions. Table~\ref{tab:efficiency} reports input and output tokens separately, while memory text size is measured over the stored textual representation. The latency measurements in that table depend on GPU load and request scheduling.

\paragraph{Temporal hit rate.}
As described in Sec.~\ref{sec:main_results} of the main paper, hit rate is computed at the question level. A question counts as a hit when at least one retrieved memory item temporally overlaps an annotated target time; multiple matching items contribute one hit. The EgoLifeQA and Ego-R1 Bench comparisons cover 500 and 300 questions, respectively.

\subsection{Retrieval Budget Sensitivity}
\label{sec:evamm-supp-comparisons}
EvaMM has the ability to retrieve related evidence in a single search, which allows it to answer questions accurately in just a few retrieval rounds. In the main experiments (Sec.~\ref{sec:exp}), its default maximum retrieval budget is set to three rounds per question. We further compare EvaMM with four baselines on EgoLifeQA under matched retrieval budgets of one, three, and five rounds. EvaMM achieves the highest accuracy and uses the fewest total tokens per question at every limit (Fig.~\ref{fig:evamm-supp-budget}, Table~\ref{tab:evamm-supp-budget}).

We observe a slight decrease in accuracy when the maximum retrieval budget is increased from three to five rounds. With the five-round limit, only 7.0\% of questions use more than three searches. Among these, we find cases where the agent continues searching after identifying a plausible answer. For example, on a question about who introduced the glasses at a caf\'e (question 321), the agent favored the correct option after three searches but searched again for confirmation. In its final reasoning, it weighed contributions from several people and selected a different, incorrect option. This case suggests that when sufficient evidence has already been gathered in a few rounds, further searches may introduce noisy evidence and make it harder to choose among plausible answers.

\twocolumn[{
\begin{minipage}{0.9\textwidth}
\section{Qualitative Analysis}
\subsection{Retrieval Entry Granularity}
\centering
  \includegraphics[width=\linewidth]{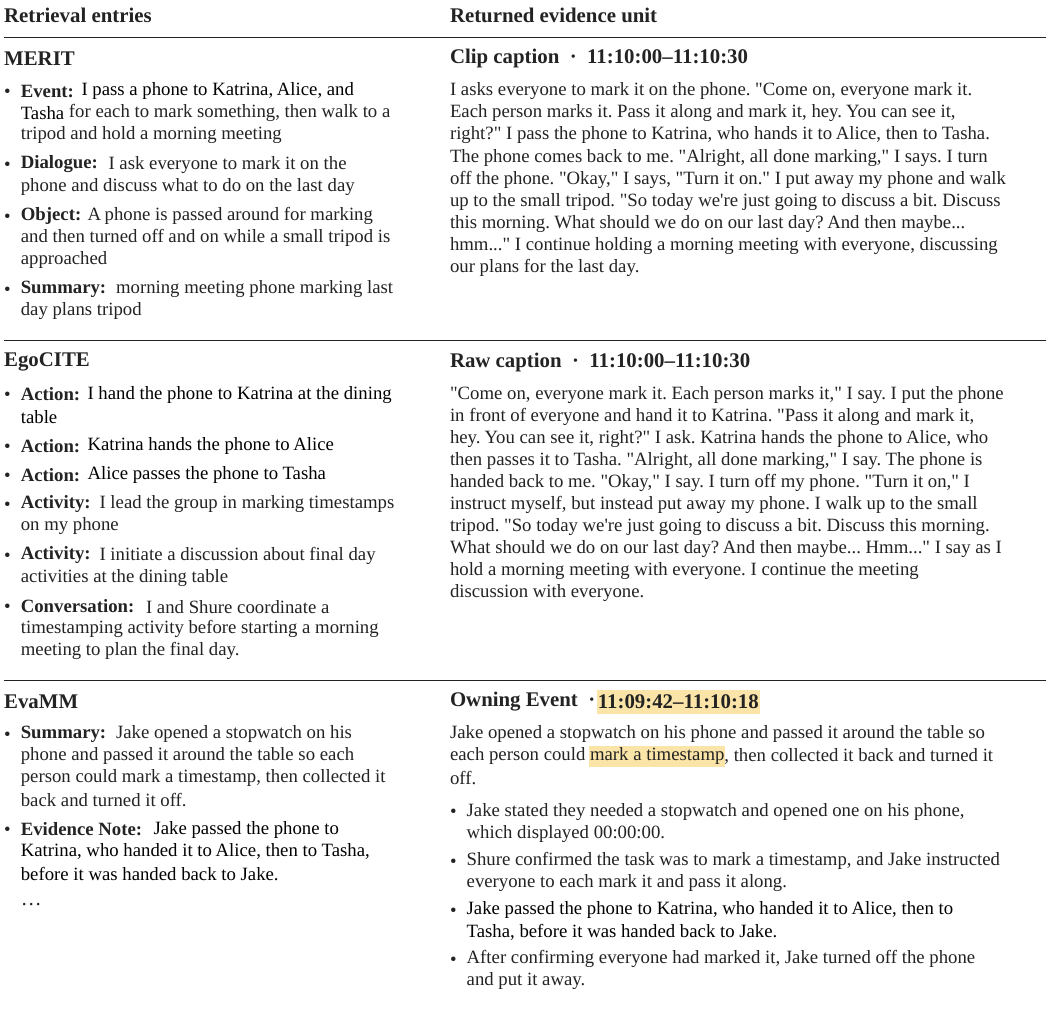}
  \captionof{figure}{Retrieval entries and linked evidence for the
  same Day~1 phone handoff. MERIT and EgoCITE entries link to the same 30-second clip.
  EvaMM retrieves a Note along with its owning Event. Shading marks
  the Event interval and the stated purpose.}
  \label{fig:evamm-supp-granularity}
\end{minipage}
}]

Figure~\ref{fig:evamm-supp-granularity} compares how the same Day~1 phone handoff is indexed using MERIT~\cite{merit} clip keys, EgoCITE~\cite{egocite} atomic action entries, and Evidence Notes. EvaMM's Event spans the boundary of the fixed 30-second clip, bringing the phone handoff together with its purpose of marking a timestamp on the stopwatch. Its summary captures this context, while its Notes preserve details such as the recipient order. Retrieving any Note in Fig.~\ref{fig:evamm-supp-notes} returns the associated Event and its surrounding evidence.

Across Jake's EgoLife recording, Evidence Notes have a median of 20 words, compared with 9 words for MERIT keys and EgoCITE action or utterance entries. Each Note provides a fine-grained retrieval entry for a distinct information focus, while retaining related details that help distinguish it from similar entries.

\twocolumn[{
\begin{minipage}{\textwidth}
\subsection{Relational Search Paths}
\centering
  \includegraphics[width=\linewidth,height=.78\textheight,keepaspectratio]{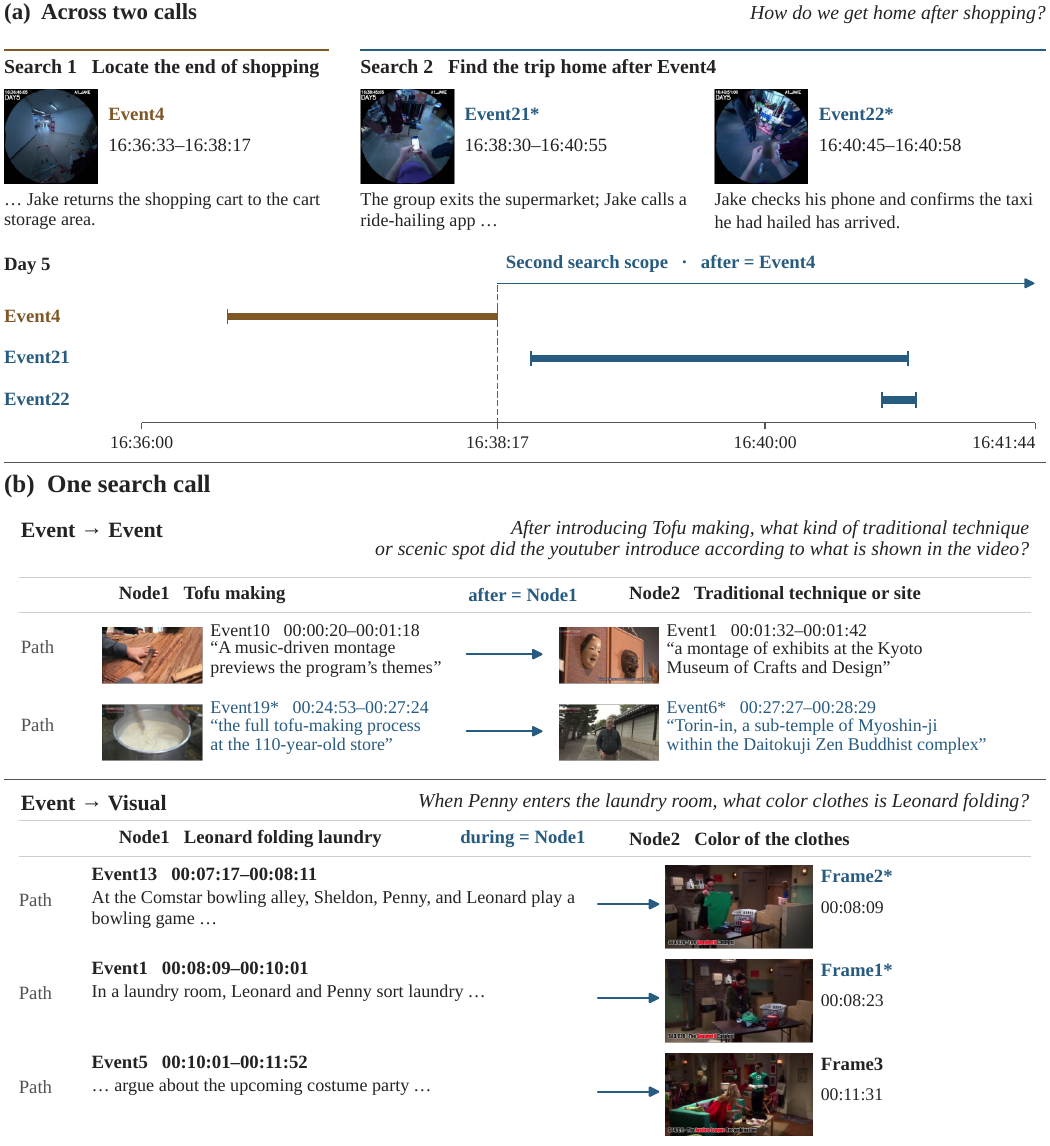}
  \captionof{figure}{Instance-anchored retrieval in three recorded
  examples. (a) On EgoLifeQA (question 369), the second search starts at
  the end of \texttt{Event4} and stops at the question cutoff. (b) On
  Video-MME (Long), each row binds both nodes of one call. The
  Event-to-Event example shows two paths from question 616-3. The
  Event-to-Visual example shows all three paths from the second call
  for question 709-3, ordered by Event start time. Times are rounded
  to the nearest second. Asterisks mark evidence used in answering.}
  \label{fig:evamm-supp-anchor}
\end{minipage}
}]

Figure~\ref{fig:evamm-supp-anchor} shows how temporal relations are resolved across calls and within a call. Across calls, \texttt{after=Event4} anchors the next query to the end of a previously retrieved Event. Within a call, \texttt{during=Node1} restricts frame search to each candidate Event's own interval. The returned paths preserve the Event associated with each retrieved frame. Table~\ref{tab:evamm-supp-trace} shows the Event-to-Event example in more detail, including the linked queries, selected paths, and the agent's reasoning.

\twocolumn[{
\begin{minipage}{\textwidth}
\captionof{table}{An executed single-call relational retrieval trace for
Video-MME (Long), question 616-3, shown in Fig.~\ref{fig:evamm-supp-anchor}(b). The search call and final choice are shown in full; reasoning and returned paths are excerpts. Event times are rounded to the nearest second.}
\label{tab:evamm-supp-trace}
\smallskip
\small
\setlength{\tabcolsep}{6pt}
\renewcommand{\arraystretch}{1.18}
\begin{tabular}{@{}p{.15\textwidth}p{.80\textwidth}@{}}
\toprule
\textbf{Question} & After introducing Tofu making, what kind of traditional
technique or scenic spot did the youtuber introduce according to what is
shown in the video? \\
\textbf{Choices} & A. A Buddhist temple. \quad B. Kyoto Museum. \quad
C. Nishiki Market. \quad D. Folding fan workshop. \\
\midrule
\textbf{Reasoning} & ``The question asks what the YouTuber introduced
after Tofu making - a traditional technique or scenic spot. The choices
are: A Buddhist temple, Kyoto Museum, Nishiki Market, Folding fan
workshop. Let me search for events related to Tofu making and what comes
after it.'' \\
\textbf{Search} & \texttt{search(nodes=[}\par
\texttt{\{"query": "Tofu making introduction",}\par
\texttt{"keywords": ["tofu", "making", "traditional"]\},}\par
\texttt{\{"query": "traditional technique scenic spot temple museum market workshop",}\par
\texttt{"after": "Node1",}\par
\texttt{"keywords": ["temple", "museum", "market", "workshop", "folding fan"]\}])} \\
\textbf{Path excerpts} & \textbf{Path A} \quad \texttt{Event10} $\rightarrow$ \texttt{Event1}\par
\texttt{Event10} (00:00:20--00:01:18): ``A music-driven montage previews the program's
themes---handicrafts, cuisine, and architecture ...'' The cuisine montage
includes ``a block of white tofu set in water''.\par
\texttt{Event1} (00:01:32--00:01:42): ``The camera presents a montage of exhibits at the Kyoto
Museum of Crafts and Design ...''\par\smallskip
\textbf{Path B} \quad \texttt{Event19} $\rightarrow$ \texttt{Event6}\par
\texttt{Event19} (00:24:53--00:27:24): ``Continuing the Kyoto tofu segment, the full
tofu-making process at the 110-year-old store is shown: the soaked
soybean pulp is boiled and pressed to yield soy milk, a coagulant is
added ...''\par
\texttt{Event6} (00:27:27--00:28:29): ``After the tofu segment, the program moves to Torin-in,
a sub-temple of Myoshin-ji within the Daitokuji Zen Buddhist complex,
introducing shojin ryori (Buddhist vegetarian cuisine) ...'' \\
\textbf{Reasoning} & ``Looking at the evidence: ... Event19
(00:24:53--00:27:24): This is the tofu-making segment. ... Event6
(00:27:27--00:28:29): `After the tofu segment, the program moves to
Torin-in, a sub-temple of Myoshin-ji within the Daitokuji Zen Buddhist
complex, introducing shojin ryori (Buddhist vegetarian cuisine)'.
So after the tofu segment, the next segment introduces a Buddhist temple
(Torin-in, a sub-temple of Myoshin-ji within the Daitokuji Zen Buddhist
complex). ... The answer is A - A Buddhist temple.'' \\
\midrule
\textbf{Final answer} & A. A Buddhist temple. \\
\bottomrule
\end{tabular}
\end{minipage}
}]

\twocolumn[{
\begin{minipage}{\textwidth}
\section{Selected Prompt Instructions}
\label{sec:evamm-supp-prompts}
The following excerpts present selected instructions used for memory construction and question answering on EgoLifeQA.

\subsection{Memory Construction}
\begin{tcolorbox}[colback=white,colframe=black,boxrule=0.8pt,arc=4pt,left=6pt,right=6pt,top=5pt,bottom=5pt]
\small\raggedright

\par\smallskip\noindent\# Events and Summaries\par
\par\vspace{1pt}\noindent -\ Each Event covers one coherent local activity or interaction. Separate distinct activities, including concurrent ones; shared setting, people, or time alone does not justify merging them. Assign details to the activity they concern, not simply the nearest Event.\par
\par\vspace{1pt}\noindent -\ Write a concise, accurate overview of the Event's central activity and any defining outcome. Retain the experience subjects' names. Leave supporting details to Evidence Notes.\par

\par\smallskip\noindent\# Evidence Notes\par
\par\vspace{1pt}\noindent -\ Preserve all distinct meaningful information, including brief specific remarks, requests, refusals, preferences, concerns, and secondary details absent from the summary. Summary brevity must not reduce Evidence Note coverage.\par
\par\vspace{1pt}\noindent -\ Organize the Event's meaningful information into complete, self-contained units. Keep a connected exchange or action sequence together, preserving its participants, specifics, and qualifiers. Resolve references within the unit using grounded context; separate unrelated information.\par
\par\vspace{1pt}\noindent -\ Omit filler, empty acknowledgments, and incidental movements or scene descriptions with no distinct information. Retain actions and object handling when they explain what happened or changed. Merge redundant descriptions of the same occurrence, while retaining distinct occurrences and meaningful changes. Do not create an Evidence Note per utterance, observation, or physical step, or target an Evidence Note count.\par
\par\vspace{1pt}\noindent -\ Preserve attribution, negation, uncertainty, and intended versus completed actions. First-person captions refer to wearer\_identity; first-person transcripts refer to the speaker when reliably identifiable. Resolve references only from grounded evidence or supplied context, without inventing identities, causes, or outcomes. Preserve corrections with the claims they revise.\par
\par\vspace{1pt}\noindent -\ Every new Evidence Note must contain new information directly supported by fresh evidence\_refs. Context and historical memory may clarify references but cannot establish new actions or claims. Use context\_evidence\_refs for context and event\_evidence\_refs for summary claims needing additional support. Use evidence\_notes=[] when no new meaningful information remains. Do not generate keywords.\par

\par\smallskip\noindent\# Cross-Window Continuation\par
\par\vspace{1pt}\noindent -\ Continue an Event only when raw boundary evidence on either side shows the same local activity or interaction continuing. Match continuations one-to-one; distinct activities belong in separate Events even when one naturally follows another. Use window.continuation\_evidence\_refs for continuity support. Keep an Event open only while its activity or interaction remains active at the window end.\par
\par\vspace{1pt}\noindent -\ For a continuation, return summary=null to retain a prior summary that still describes the complete Event; supporting details belong in Evidence Notes. If a meaningful development changes that overview, return a replacement summary of the entire Event, preserving its central activity rather than summarizing only the current window. New Events require a summary.\par
\par\vspace{1pt}\noindent -\ previously\_recorded\_evidence\_notes are retained automatically: add only new meaningful information, including updates and distinct repeated occurrences. Do not copy or cite historical Evidence Notes as fresh evidence. Cite necessary continuation\_evidence\_refs; otherwise use [].\par
\end{tcolorbox}
\captionof{figure}{Selected instructions for Event memory construction.}
\label{fig:evamm-supp-prompt-build}
\end{minipage}
}]
\twocolumn[{
\begin{minipage}{\textwidth}
\subsection{Search Agent}
\begin{tcolorbox}[colback=white,colframe=black,boxrule=0.8pt,arc=4pt,left=6pt,right=6pt,top=5pt,bottom=5pt]
\small\raggedright

\par\smallskip\noindent\# Workflow and Tools\par
\par\vspace{1pt}\noindent -\ Make exactly one tool call per response.\par
\par\vspace{1pt}\noindent -\ Search before answering, with up to three search rounds.\par
\par\vspace{1pt}\noindent -\ Use final\_answer with only choice A, B, C, or D.\par

\par\smallskip\noindent\# Event Queries\par
\par\vspace{1pt}\noindent -\ Pass 1--3 node objects in the nodes array.\par
\par\vspace{1pt}\noindent -\ For Event queries, name known actors and distinguishing details; leave unknown answers out.\par
\par\vspace{1pt}\noindent -\ Use keywords for known query terms; use people only for confirmed participants; answer choices do not establish participation.\par
\par\vspace{1pt}\noindent -\ Use time\_range only for a supported, narrower interval.\par

\par\smallskip\noindent\# Relation Filters\par
\par\vspace{1pt}\noindent -\ Use clear relations supported by the question to connect nodes if needed.\par
\par\vspace{1pt}\noindent -\ To link searches in one call, place the anchor Event first and reference it in a later node via Node1 or Node2 (e.g., before=\char34{}Node1\char34{}, after=\char34{}Node1\char34{}, around=\char34{}Node1\char34{}, or during=\char34{}Node1\char34{} on a visual node), representing its candidate Events without choosing one first.\par
\par\vspace{1pt}\noindent -\ Use Event or Frame labels to anchor to earlier results (a Frame uses its capture time).\par
\par\vspace{1pt}\noindent -\ Relations bind concrete instances; query text alone does not enforce them.\par
\par\vspace{1pt}\noindent -\ Keep plausible instances separate; multiple anchor Events stay separate rather than forming one time range.\par
\par\vspace{1pt}\noindent -\ Independent searches can share a call; search in separate rounds if the next query depends on inspecting evidence.\par

\par\smallskip\noindent\# Visual Queries\par
\par\vspace{1pt}\noindent -\ At most one Visual node is allowed per call.\par
\par\vspace{1pt}\noindent -\ Visual search retrieves still frames directly from the video; use it only when you need still visual details (e.g., appearance, position, or contents) either standalone or alongside Events.\par
\par\vspace{1pt}\noindent -\ To inspect frames inside specific Events, use during (e.g., during=\char34{}Event1\char34{} or during=\char34{}Node1\char34{}); use before, after, around, or time\_range for broader or relative scoping.\par
\par\vspace{1pt}\noindent -\ For a visual query, write a short visual description rather than a question, specifying only the target and the needed detail in one frame. Focus on the specific view or target state needed rather than the surrounding activity; leave out names, guesses, and answer choices.\par

\par\smallskip\noindent\# Reading Evidence\par
\par\vspace{1pt}\noindent -\ Use the latest evidence view.\par
\par\vspace{1pt}\noindent -\ Search results list what each call returned, in call order; read its original tool call for the query and filters.\par
\par\vspace{1pt}\noindent -\ Evidence paths group linked results by the search that established their relations; each line is one set of linked results.\par
\par\vspace{1pt}\noindent -\ A frame within an Event is in its time range.\par
\par\vspace{1pt}\noindent -\ A complete path verifies structural relations, not that the instances answer the question; partial paths can still help.\par
\par\vspace{1pt}\noindent -\ Check the Notes and pixels for the specific detail asked about; matching the time or scene is not enough.\par
\par\vspace{1pt}\noindent -\ One Event may cover both an action and its outcome.\par
\par\vspace{1pt}\noindent -\ Elapsed time alone does not establish that a state persisted.\par
\par\vspace{1pt}\noindent -\ Missing evidence does not prove absence; repeated evidence is not independent corroboration.\par

\par\smallskip\noindent\# Reasoning And Stopping\par
\par\vspace{1pt}\noindent -\ Use the choices to identify what to check, not as evidence.\par
\par\vspace{1pt}\noindent -\ Compare them against observations, clues, and contradictions; separate what the evidence shows from what you infer.\par
\par\vspace{1pt}\noindent -\ If you search again, target a specific uncertainty; if the question or reference Event is ambiguous, include an independent query without filters based only on that assumption.\par
\par\vspace{1pt}\noindent -\ Keep restrictions stated in the question.\par
\par\vspace{1pt}\noindent -\ Change the query, scope, or tool if searches add nothing.\par
\par\vspace{1pt}\noindent -\ Answer when the evidence distinguishes the options or further search is unlikely to help; choose the best-supported option even if uncertain.\par
\end{tcolorbox}
\captionof{figure}{Selected instructions for the retrieval and answering agent.}
\label{fig:evamm-supp-prompt-search}
\end{minipage}
}]

\end{document}